\documentclass[lettersize,journal]{IEEEtran}

\usepackage{amsmath,amsfonts,amssymb}
\usepackage{algorithmic}
\usepackage{algorithm}
\usepackage{array}
\usepackage[caption=false,font=normalsize,labelfont=sf,textfont=sf]{subfig}
\usepackage{textcomp}
\usepackage{stfloats}
\usepackage{url}
\usepackage{verbatim}
\usepackage{graphicx}
\usepackage[table]{xcolor}
\usepackage{threeparttable}
\usepackage{booktabs}
\usepackage{xspace}
\usepackage{cite}

\def\BibTeX{{\rm B\kern-.05em{\sc i\kern-.025em b}\kern-.08em
    T\kern-.1667em\lower.7ex\hbox{E}\kern-.125emX}}
\usepackage{balance}
\providecommand{\sysname}{ANCHOR\xspace}
\newcommand{\act}[1]{\texttt{#1}}

\newif\ifextended
\extendedfalse
\newcommand{\extref}[1]{\ifextended Appendix~\ref{#1}\else the supplementary material\fi}

\newcommand{\edit}[1]{#1}

\begin{document}

\title{ANCHOR: An Executive Runtime Harness for Zero-Shot Vision-Language Navigation and Mobile Manipulation}

\author{
    \IEEEauthorblockN{
        Aathman Tharmasanthiran\textsuperscript{1},
        Robin M. A. Eshraghi\textsuperscript{1},
        Jayanth Srinivasa\textsuperscript{2},
        Akshay Jajoo\textsuperscript{2},
        Upinder Kaur\textsuperscript{1}
    }\par
    \IEEEauthorblockA{
        \textsuperscript{1}Purdue University,
        West Lafayette, IN, USA
    }\par
    \IEEEauthorblockA{
        \textsuperscript{2}Cisco Systems, Inc.,
        San Jose, CA, USA
    }
}

\markboth{ Preprint Version.}%
{Tharmasanthiran \MakeLowercase{\textit{et al.}}: ANCHOR: An Executive Runtime Harness for Robot Autonomy}

\maketitle

\begin{abstract}
End-to-end vision-language-action (VLA) policies entangle high-level semantic reasoning with embodiment-specific motor control, leading to severe performance drops under scene layout or robot morphology shifts. Modular tool-calling agents decouple low-level control, yet still rely on foundation models to track task state in text transcripts, judge visual groundings, and dispatch irreversible physical motions. We contend that dependable zero-shot robot autonomy depends on moving these executive responsibilities into a dedicated runtime harness. We present \sysname, a verify-before-commit executive harness in which stateless, interchangeable vision-language model (VLM) planners act exclusively through typed semantic primitives. Geometric adapters lift 2D images and map points into 3D metric goals for off-the-shelf mapping, navigation, segmentation, and grasping modules. To resolve the standoff mismatch between obstacle-inflated base navigation and close-range perception, a visibility-constrained whole-body inverse kinematics solver couples base placement with 6-DoF manipulation. Programmatic transition rules update task checklists and uncertainty-aware spatial memory directly from execution outcomes, while multi-stage visual gates screen flawed groundings before motion and audit trajectories afterward. Operating zero-shot without demonstrations, \sysname improves R2R-CE navigation success from 48.0\% to 63.0\% over a matched-backbone tool-calling agent and raises mean partial-completion q-scores from 26.6\% to 67.3\% across five embodiment-adapted OmniGibson household tasks over the demonstration-trained 2025 BEHAVIOR Challenge winner.
\end{abstract}


\section{Introduction}

\begin{figure}[t]
\centering
\includegraphics[width=0.94\linewidth]{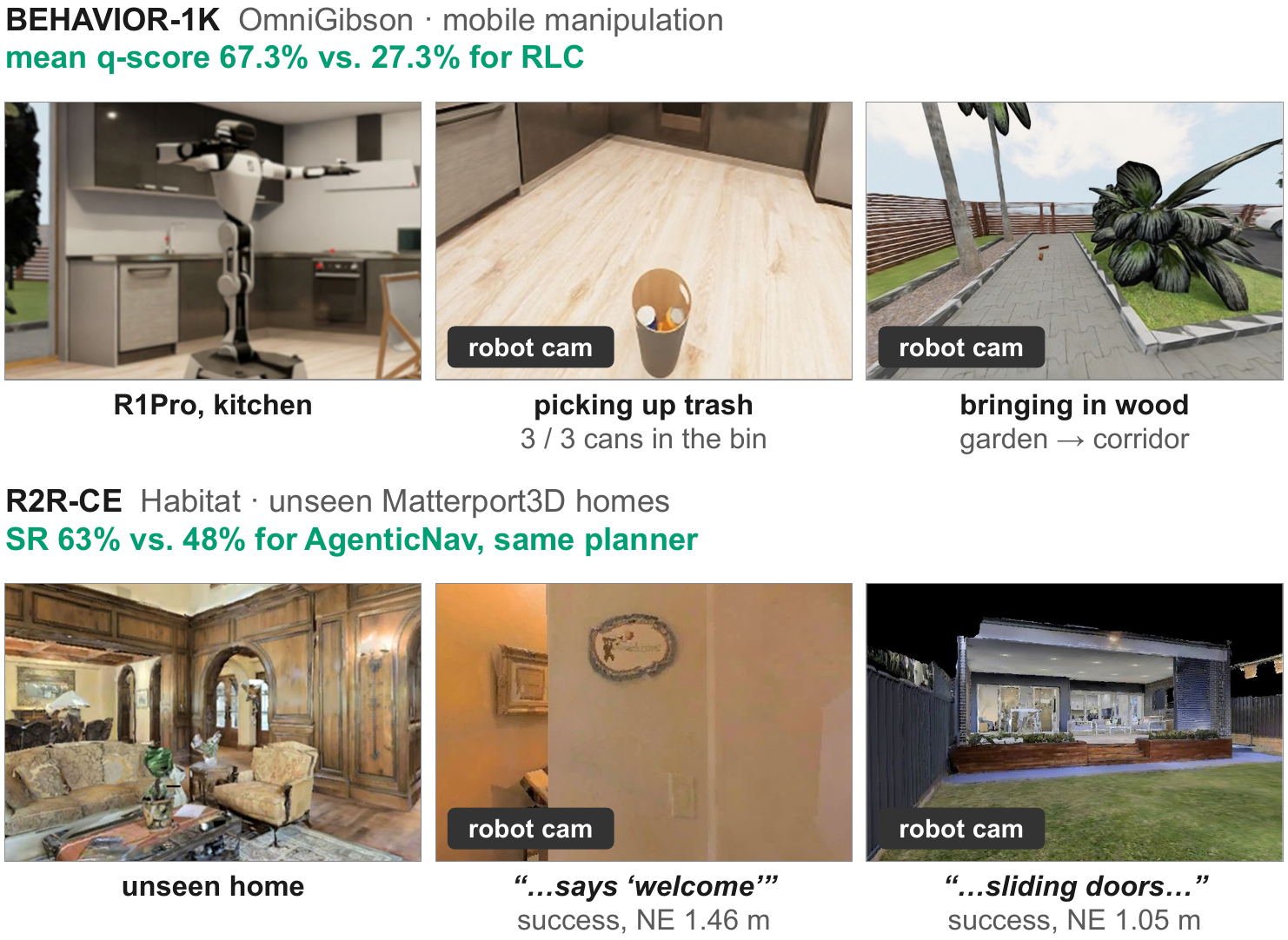}
\caption{Zero-shot cross-domain deployment of \sysname without robot demonstrations or task-specific prompt tuning on BEHAVIOR-1K (top) and Matterport3D homes on R2R-CE 
bottom) tasks.}
\label{fig:first_image}\vspace{-1.0em}
\end{figure}

\IEEEPARstart{A}{n} instruction such as ``take the soda from the fridge and leave it by the sink'' is brief to state yet demanding to execute. A robot must traverse unseen rooms, locate occluded items, coordinate base and arm motion, and recover when routes or grasps fail. Every action must be grounded in live sensor data, and task state must remain consistent across long horizons without building-specific retraining (Fig.~\ref{fig:first_image}).

Recent end-to-end vision-language-action (VLA) models address language-conditioned control by mapping visual observations and text instructions directly to motor commands for manipulation~\cite{brohan2023rt2,kim2024openvla,wen2025tinyvla,black2025pi05} and legged or wheeled navigation~\cite{cheng2025navila,wei2026streamvln,wei2026dualvln,glossop2026cast}. Although internet-scale pretraining imparts broad semantic priors, action decoding remains tightly coupled to the state and viewpoint distributions of robot demonstrations. For example, VLA policies that exceed 90\% nominal success on standard tabletop benchmarks drop to 0\% when object layouts or task compositions change~\cite{zhou2025liberopro}, and initial-pose perturbations reduce success~\cite{fei2026liberoplus}. Across multi-room horizons, small inaccuracies compound rapidly~\cite{fan2025longvla}, which has limited leading demonstration-trained VLAs~\cite{qu2025comet}.

An alternative paradigm layers foundation models atop modular robotics stacks to sequence skills~\cite{ahn2022saycan}, synthesize policy code~\cite{liang2023codeaspolicies}, invoke mapping and navigation tools~\cite{li2026agenticnav,shah2025bumble,korekata2025affordancerag}, or supervise learned visuomotor sub-policies~\cite{gemini2025robotics15}. Exposing modular controllers as callable tools, however, does not guarantee reliable physical execution. Most agentic frameworks leave the foundation model in direct control of the execution loop, where its growing text transcript serves as task memory, its internal self-assessment validates visual grounding, and its parsed tool calls dispatch directly to actuators. Recent studies on software agents demonstrate that the surrounding execution runtime, or harness, governs reliability as strongly as underlying model scale~\cite{yang2024sweagent,lou2026autoharness}. Physical embodiment amplifies this sensitivity. Robot actions can be hard to reverse, workspace state is spatial and partially observable, and unscreened target predictions risk collision or task-ending misrouting~\cite{ravichandran2026roboguard}.

Consequently, three fundamental research gaps limit zero-shot vision-language robot autonomy. First, end-to-end VLAs entangle high-level semantic reasoning with embodiment-specific action generation, which impedes zero-shot transfer across modified object geometries, support heights, and room layouts. Second, modular tool-calling VLM agents rely on unstructured conversation transcripts and open-loop action dispatch, leaving long-horizon execution vulnerable to state drift, spatial looping, and unscreened visual groundings. Third, concurrent embodied guardrails and harnesses remain siloed by domain or abstraction level. Existing frameworks either enforce symbolic safety rules without inspecting pixel-level visual groundings~\cite{ravichandran2026roboguard,wang2026thea} or operate strictly within isolated navigation~\cite{chen2026harnessvln,song2025vlmsocialnav} or fixed-base tabletop regimes~\cite{bi2026vlatouch,chen2026showharness,qu2026roboharness}. As a result, prior systems leave the kinematic-perceptual standoff gap in mobile manipulation unresolved, wherein obstacle-inflated 2D navigation costmaps halt the robot base outside arm reach, while naive base advances push targets out of head-camera visibility and valid depth-sensing range.

To address these gaps, we elevate the runtime harness to a first-class architectural layer for embodied autonomy. We formalize a robotic executive harness as a stateful runtime mediator that governs all interaction between a stateless VLM planner and modular perception-control stacks. Rather than encoding execution discipline inside neural weights or brittle prompts, our formulation assigns four core functions to deterministic runtime software. First, it restricts action authority to typed semantic primitives with bounded workspace parameters. Second, it maintains externalized state so task checklists, visited regions, and 3D object states update strictly from verified sensor and controller outcomes. Third, it enforces verify-before-commit gating to intercept or refine flawed groundings prior to physical motion. Fourth, it provides structured fallback recovery and planner substitutability when perception, kinematics, or VLM queries fail. Our contributions are:

\begin{itemize}
    \item \textbf{Formalized Verify-Before-Commit Executive Harness.} We formulate \sysname, an executive runtime architecture that decouples stateless VLM deliberation from stateful metric execution through typed semantic primitives, outcome-driven state transitions, pre-commit gating, and model-agnostic fallback rules.

    \item \textbf{Visibility-Constrained Standoff Resolution for Mobile Manipulation.} We resolve the kinematic-perceptual standoff gap between obstacle-inflated 2D base navigation and close-range 3D grasping by coupling 3D object memory and causal Behavior Domain Definition Language (BDDL) scheduling with a camera-constrained whole-body IK optimization.

    \item \textbf{Risk-Asymmetric Grounding Verification and Trajectory Auditing.} We introduce multi-stage visual pre-motion gates that apply stricter veto thresholds to high-cost topological errors (such as doorway overshoots and specular glass hits) than to recoverable short steps, paired with post-motion visual route auditors that detect wrong-room entries missed by metric goal tolerances.

    \item \textbf{Zero-Shot Cross-Domain Validation and Module Attribution.} Without task demonstrations, \sysname improves zero-shot R2R-CE navigation success by 15.0 \% points over matched-backbone AgenticNav~\cite{li2026agenticnav} and raises mean partial-completion q-scores by 40.7 \% points over demonstration-trained RLC~\cite{larchenko2025rlc} across five embodiment-adapted OmniGibson tasks, with ablations confirming that each gating and memory module contributes to navigation success.
\end{itemize}

\section{Related Work}

\textit{Vision-language-action policies.} End-to-end VLAs adapt pretrained vision-language representations to robotic manipulation~\cite{brohan2023rt2,kim2024openvla,wen2025tinyvla,black2025pi05} and video-conditioned navigation~\cite{cheng2025navila,wei2026streamvln,wei2026dualvln}. Recent extensions augment frozen or fine-tuned VLA backbones with dual-level tactile controllers for contact-rich tasks~\cite{bi2026vlatouch}, counterfactual instruction relabeling for navigation~\cite{glossop2026cast}, hierarchical VLM task planners~\cite{gemini2025robotics15}, or learned subtask progression heads~\cite{fan2025longvla}. Despite strong in-distribution performance, these policies encode spatial memory, progress tracking, and actuator kinematics implicitly within learned weights, requiring additional demonstrations or fine-tuning whenever embodiments or scene layouts shift. \sysname instead externalizes state tracking, grounding verification, and whole-body kinematic coupling into a transparent, zero-shot runtime.

\textit{Foundation models with modular robotics stacks.} Modular frameworks leverage foundation models to sequence affordance-scored skills~\cite{ahn2022saycan}, generate robot control code~\cite{liang2023codeaspolicies}, retrieve affordance-aware episodic memories~\cite{korekata2025affordancerag,buoso2025select2plan}, or coordinate building-wide navigation and manipulation skills~\cite{shah2025bumble}. Open-vocabulary pointing models such as RoboPoint~\cite{yuan2024robopoint} and MolmoPoint~\cite{clark2026molmopoint} further connect semantic reasoning to 3D geometry by predicting 2D target pixels. Similarly, zero-shot continuous VLN agents reason over candidate waypoints, semantic maps, or callable navigation tools~\cite{qiao2025opennav,shi2025smartway,chen2025canav,li2026agenticnav}. Nevertheless, conventional tool-calling pipelines store history in raw conversation transcripts and execute predicted pixels or waypoints open-loop. \sysname retains pixel-level semantic grounding while shifting memory management and pre-execution screening into deterministic runtime software.

\textit{Embodied harnesses, scene representations, and execution monitoring.} Studies in autonomous software engineering established that constrained action interfaces and sandboxed execution loops substantially improve foundation-model reliability~\cite{yang2024sweagent,wang2024codeact,lou2026autoharness}. Concurrent robotics works explore domain-specific harnesses, including rule-hooked scene graphs in Thea~\cite{wang2026thea}, waypoint verification in HarnessVLN~\cite{chen2026harnessvln}, and bounded tabletop primitives in Show-Harness and RoboHarness~\cite{chen2026showharness,qu2026roboharness}. In parallel, dynamic open-vocabulary 3D scene graphs and frontier maps guide long-horizon exploration and search~\cite{honerkamp2024momallm,yan2025dovsg,zhang2025apexnav,gong2026ascent}, while VLM evaluators support local social-cost scoring~\cite{song2025vlmsocialnav}, post-hoc failure summarization~\cite{liu2023reflect}, mid-rollout misalignment detection~\cite{guo2024doremi}, test-time action sampling~\cite{kwok2025robomonkey}, and temporal-logic shielding~\cite{ravichandran2026roboguard}. Drawing inspiration from classical three-layer robot executives~\cite{gat1998three}, \sysname unifies multi-room navigation and whole-body mobile manipulation within a single verify-before-commit harness.

\section{The \sysname Harness}
\label{sec:harness}

\begin{figure*}[t]
\centering
\includegraphics[width=0.90\textwidth]{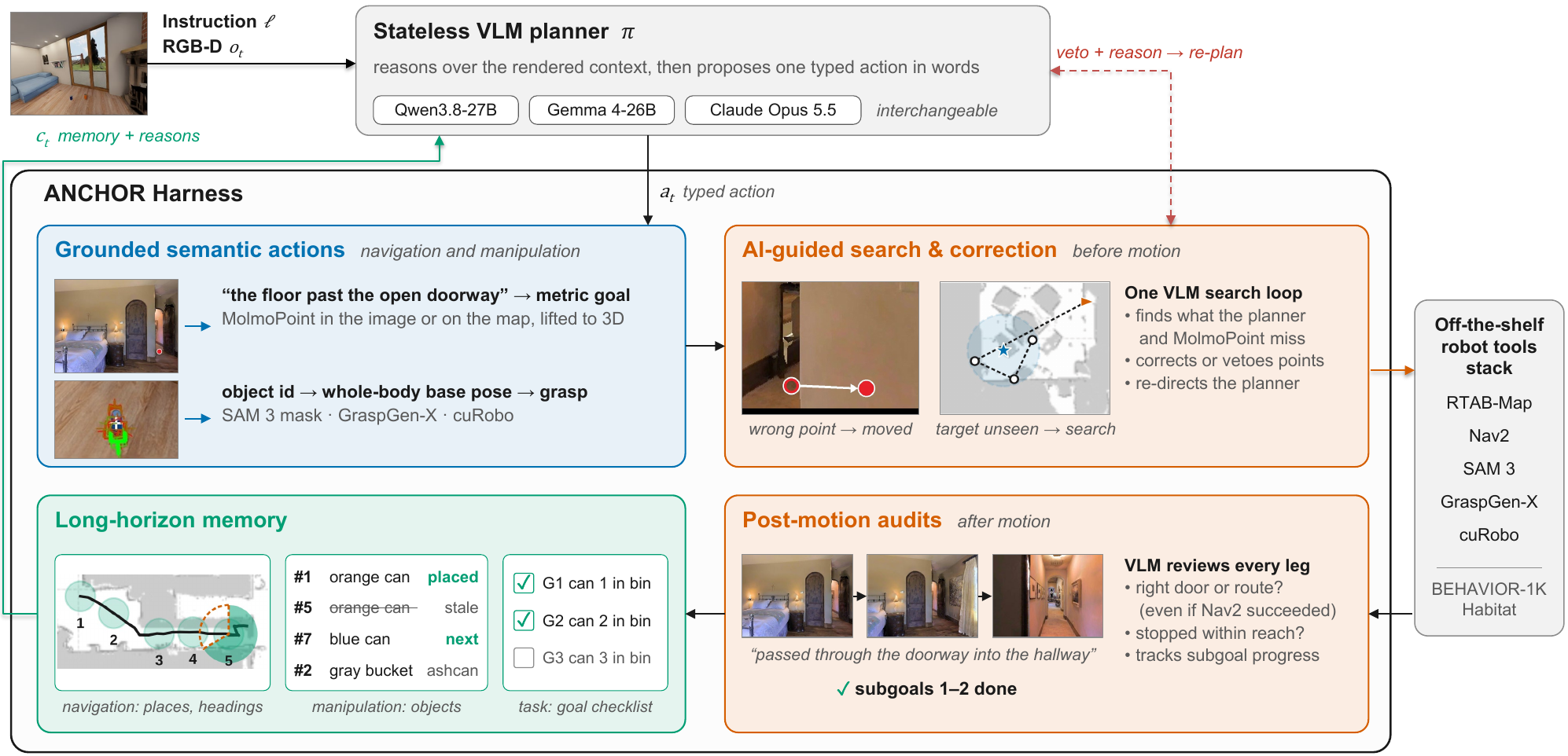}
\caption{System architecture of the \sysname executive runtime harness. Given RGB-D observations $o_t$, language instruction $\ell$, and structured context $c_t$ rendered from programmatic memory $\mathcal{S}$ and prior gate feedback, an interchangeable stateless VLM planner $\pi$ proposes a single typed semantic action $a_t \in \mathcal{A}$. Before motion occurs, multi-stage gates $\mathcal{V}$ verify, shift, or veto candidate visual groundings and trigger bounded search when targets are occluded. Approved primitives pass to geometric adapters $\mathcal{K}$ interfacing with off-the-shelf mapping, navigation, segmentation, whole-body IK, and 6-DoF grasping modules, followed by post-motion visual audits that update navigation, object, and goal-checklist memories.}
\label{fig:overview}\vspace{-1.0em}
\end{figure*}

\subsection{Problem Setting and Harness Formulation}
\label{sec:formulation}

\edit{We consider a mobile manipulator given a natural-language instruction $\ell$, optionally accompanied by a structured BDDL goal specification, and a stream of posed RGB-D observations $o_t=(I_t,D_t)$. Before deployment, the robot maps the environment once using RTAB-Map~\cite{labbe2019rtabmap}, with coarse room names annotated a single time. During online execution, RTAB-Map provides 6-DoF localization while Nav2~\cite{macenski2020marathon} plans collision-free base trajectories over global and local costmaps fused from the static occupancy grid and live 2D LiDAR scans. A pretrained VLM $\pi$ serves as a stateless high-level planner queried once per decision step, receiving task and spatial history exclusively through a structured context prompt (Fig.~\ref{fig:overview}).} Formally, we define the executive harness as the tuple $
H=\langle \mathcal{A},\, \mathcal{K},\, \mathcal{S},\, \mathcal{V},\, \rho \rangle,
\label{eq:harness}$
comprising a typed semantic action space $\mathcal{A}$, geometric adapters $\mathcal{K}=\{\kappa_a\}_{a \in \mathcal{A}}$, externalized programmatic state $\mathcal{S}$, multi-stage execution gates $\mathcal{V}$, and a deterministic context renderer $\rho$. Each decision $t$ executes\vspace{-0.5em}
\begin{align}
c_t &= \rho(o_t, s_t, f_t), \quad a_t = \pi(c_t) \in \mathcal{A}, \label{eq:propose}\\
v_t &= V(a_t; o_t, s_t) \in \{\textsc{exec},\, \textsc{corr}(\hat a_t),\, \textsc{rej}(r_t)\}, \label{eq:gate}\\
y_t &= \kappa_{a_t}(a_t; o_t), \quad s_{t+1} = \delta(s_t, a_t, y_t, o_t), \label{eq:update}
\end{align}
where $y_t$ denotes a structured adapter outcome (\emph{arrived}, \emph{failed}, or \emph{refused}), $\delta$ is a deterministic state-transition rule, and $f_{t+1}$ returns either the post-execution audit of $y_t$ or a diagnostic rejection rationale $r_t$ whenever $V$ blocks $a_t$ prior to actuation (Algorithm~\ref{alg:loop}). Four architectural invariants govern $H$:
\textit{R1 (Bounded semantic authority).} The planner $\pi$ outputs only discrete symbols in $\mathcal{A}$ parameterized by natural-language phrases or memory identifiers, delegating all metric coordinates, path planning, and 6-DoF grasp poses to $\mathcal{K}$.

\textit{R2 (Programmatic state externalization).} Subgoal checklists, execution logs, visited places, inspected viewing arcs, and 3D object states reside in $s_t \in \mathcal{S}$ and update solely via $\delta$ from verified sensor and controller reports.

\textit{R3 (Risk-asymmetric pre-execution gating).} Irreversible base or arm motions execute only after $V$ approves or refines their grounded geometry, applying stricter veto thresholds to high-penalty errors such as doorway overshoots.

\textit{R4 (Graceful fallback and planner substitution).} Verification gates fail open upon malformed VLM outputs, spatial memories suspend updates if localization degrades, and any VLM $\pi$ or adapter $\kappa_a$ can be interchanged without modifying $\mathcal{A}$.

\begin{algorithm}[t]
\caption{\sysname Decision Loop}
\label{alg:loop}
\begin{algorithmic}
\STATE $s_0 \leftarrow$ \textsc{Init}$(\ell)$ \COMMENT{task program, landmarks, checklist}
\WHILE{task open \AND budget remains}
  \STATE $a_t \leftarrow \pi(\rho(o_t, s_t, f_t))$; \textbf{if} $a_t \notin \mathcal{A}$: $f_{t+1} \leftarrow$ schema error; \textbf{continue}
  \STATE $v_t \leftarrow V(a_t; o_t, s_t)$ \COMMENT{pre-commit gate}
  \IF{$v_t = \textsc{rej}(r_t)$}
    \STATE $f_{t+1} \leftarrow r_t$; \textbf{continue}
  \ENDIF
  \STATE \textbf{if} $v_t = \textsc{corr}(\hat a_t)$: $a_t \leftarrow \hat a_t$
  \STATE $y_t \leftarrow \kappa_{a_t}(a_t; o_t)$; \ $s_{t+1} \leftarrow \delta(s_t, a_t, y_t, o_t)$
  \STATE $f_{t+1} \leftarrow y_t \cup \textsc{Audit}(a_t)$ \COMMENT{post-motion analyzers}
\ENDWHILE
\end{algorithmic}
\end{algorithm}

\subsection{Typed Semantic Action Layer}
\label{sec:actions}

\begin{table}[t]
\centering
\caption{Typed semantic action space ($\mathcal{A}$), geometric adapters ($\mathcal{K}$), and runtime gates ($\mathcal{V}$).}
\label{tab:actions}
\scriptsize
\setlength{\tabcolsep}{2pt}
\begin{tabular}{@{}p{1.72cm}p{1.10cm}p{2.90cm}p{2.0cm}@{}}
\toprule
Action & Args & Adapter (grounding $\rightarrow$ execution) & Gates \\
\midrule
\act{MOLMO\_POINT} & prompt & point $\rightarrow$ lift \eqref{eq:depth}--\eqref{eq:lift} $\rightarrow$ Nav2 & pre: stale, verify, correct; \\
\act{MAP} & room & map point $\rightarrow$ $\Phi_t^{-1}$ \eqref{eq:mapinv} $\rightarrow$ Nav2 & pre: map analyzer; post: traversal \\
\act{MOVE\_NEAR} & object & as \act{MOLMO\_POINT}; \edit{$0.45\,\text{m}$} standoff & as above; post: approach \\
\act{TURN\_L/R}$(\theta)$ & angle & in-place rotation & bounded $\theta$; visit arc \\
\act{MOVE\_BACK}$(d)$ & distance & straight reverse & $d \le 1.0\,\text{m}$ \\
\act{CLIMB\_STAIRS} & up/down & next floor, map switch & at stair foot \\
\act{PICK} & object & SAM~3 mask $\rightarrow$ depth $\rightarrow$ GraspGen-X & mask, WB-IK feasibility \\
\act{PLACE} & prompt & point $\rightarrow$ lift $\rightarrow$ arm release & depth; checklist \\
\act{GOTO\_VIEW} & view & stored landmark view $\rightarrow$ Nav2 & refused if no match \\
\act{AI\_SEARCH} & object & hypothesis $\rightarrow$ bounded search \eqref{eq:search} & pre: point gates \\
\act{GOAL\_SOLVER} & objects & BDDL parse $+$ VLM matching & order \eqref{eq:dep} in code \\
\act{CODE} & Python & sandbox exposing only $\mathcal{A}$ & per-call gates \\
\bottomrule
\end{tabular}\vspace{-2.0em}
\end{table}

\textit{Image-space and map-space grounding.} Table~\ref{tab:actions} details the primitives in $\mathcal{A}$. When $\pi$ invokes \act{MOLMO\_POINT}, MolmoPoint~\cite{clark2026molmopoint} predicts a 2D pixel $(u,v)$ in $I_t$ matching a natural-language target description. Single-pixel RGB-D depth readings frequently drop out on specular glass, metallic appliances, or dark upholstery. Whenever $D_t(u,v)$ falls below the sensor minimum range $z_{\min}$, the adapter estimates robust local depth across valid neighbors $\mathcal{D}_p(u,v)=\{D_t(u',v')>z_{\min} : (u',v')\in\mathcal{N}_p(u,v)\}$ within a $(2p{+}1)^2$ pixel window via
\begin{equation}
z = \begin{cases} D_t(u,v), & D_t(u,v) > z_{\min},\\ \operatorname{median}\,\mathcal{D}_p(u,v), & \text{otherwise},\end{cases}
\label{eq:depth}
\end{equation}
returning a structured refusal if $\mathcal{D}_p(u,v)$ is empty. Using camera intrinsics $K$ and the synchronized RTAB-Map kinematic chain, the pixel lifts to global map coordinates
\begin{equation}
\begin{bmatrix} p_{\mathrm{map}} \\ 1 \end{bmatrix}
= T^{\mathrm{map}}_{\mathrm{odom}}\, T^{\mathrm{odom}}_{\mathrm{base}}\, T^{\mathrm{base}}_{\mathrm{cam}}
\begin{bmatrix} z\,K^{-1}[u\ v\ 1]^{\top} \\ 1 \end{bmatrix},
\label{eq:lift}
\end{equation}
which dispatches planar goal coordinates to Nav2 \edit{after snapping them to the nearest free costmap cell (refusing the goal if none exists)} while projecting the active Nav2 path back onto $I_t$ for visual inspection. To route toward rooms outside the current camera frustum, \act{MAP} renders the global occupancy grid, room labels, robot pose, and active path onto an image canvas of pixel height $H_c$. MolmoPoint grounds a pixel $(u,v)$ on this map image, and the adapter recovers metric goal coordinates by inverting the orthographic rendering transform $\Phi_t$ (detailed in \extref{app:map}) as
\begin{equation}
(x_g, y_g) = \Phi_t^{-1}(u,\; H_c - v).
\label{eq:mapinv}
\end{equation}

\textit{Manipulation and \edit{programmatic} composition.} \edit{For object interaction, \act{PICK} and \act{PLACE} take a tracked object identifier from memory, relocalize the target at close range, and execute coordinated whole-body grasping or placement (Section~\ref{sec:manip}). To prevent manipulator collisions during approach, \act{MOVE\_NEAR} \edit{shifts the lifted goal $0.45\,\text{m}$ back toward the robot along the line of approach} to preserve bimanual arm clearance. Conversely, when close furniture occludes the head camera or restricts arm swing, \act{MOVE\_BACK} reverses straight up to $1.0\,\text{m}$, a bound chosen to keep the base within recently traversed LiDAR free space. Finally, \act{CODE} executes planner-synthesized Python snippets inside a restricted sandbox exposing only $\mathcal{A}$~\cite{wang2024codeact}, compressing multi-step panoramic scans into a single VLM query while routing every nested call through $\mathcal{V}$. In multi-floor scenes, \act{CLIMB\_STAIRS} handles floor-map transitions once the robot reaches a staircase base.}

\subsection{Programmatic State and Spatial Memory}
\label{sec:memory}

\textit{Task program and causal} goal solver. At episode start, $\pi$ parses $\ell$ into an ordered subgoal list and up to four visual landmarks, bounding per-step open-vocabulary detection latency. When a structured BDDL goal is provided, \act{GOAL\_SOLVER} decomposes the \texttt{:goal} block into atomic predicates $c_i=(\rho_i,o_i,d_i)$ specifying spatial relation $\rho_i$, target object $o_i$, and destination $d_i$. It prunes predicates already satisfied in \texttt{:init} and enforces the causal precedence constraint $
c_j \prec c_i \quad \text{whenever} \quad d_i = o_j,
\label{eq:dep}$
ensuring that movable containers or support receptacles are placed before items destined to rest on or inside them. A single VLM query aligns open-vocabulary visual detections with canonical BDDL symbols and prioritizes currently visible objects, after which deterministic code re-enforces \eqref{eq:dep}. Goal predicates are marked complete only after confirmed \act{PLACE} execution and automatically reopen if a subsequent \act{PICK} disturbs the placed object, avoiding any access to simulator ground truth.

\textit{Execution, spatial, and bounded search memory.} At runtime, $\delta$ records adapter outcomes, gripper occupancy, cumulative yaw rotation, and a subsampled visual history. Visited base poses within $r_m=1.5\,\text{m}$, corresponding to room-scale waypoint spacing, cluster into discrete place nodes $p$. Across visits to $p$, camera headings $\psi_k$ with horizontal field of view $\phi$ accumulate into an inspected angular set $\mathcal{A}_p = \bigcup_k [\psi_k - \tfrac{\phi}{2},\; \psi_k + \tfrac{\phi}{2}]$ discretized into $10^\circ$ bins. Rendering uninspected angular sectors to $\pi$ prevents redundant in-place rotations and triggers explicit loop warnings upon repeated place visits. Detected landmarks lift to 3D \edit{using the median depth over the central half of their bounding box} and \eqref{eq:lift}, merge within a \edit{$0.25\,\text{m}$} spatial tolerance \edit{(keeping adjacent same-class objects distinct)}, and cache reference crops for \act{GOTO\_VIEW}. When a required target remains occluded inside a candidate room, \act{AI\_SEARCH} lifts a VLM-proposed region hypothesis $(x_g,y_g)$ and samples collision-free viewpoints $\mathcal{C}_{\mathrm{free}}$ within search radius $r_s$:
\begin{equation}
\mathcal{S}_{\mathrm{s}} = \{(x,y) : \lVert (x,y)-(x_g,y_g)\rVert_2 \le r_s\} \cap \mathcal{C}_{\mathrm{free}},
\label{eq:search}
\end{equation}
visiting \edit{up to two} viewpoints that expose occluded sides of the region until the target is detected.

\subsection{Object Memory and Whole-Body Mobile Manipulation}
\label{sec:manip}

\textit{Range-aware \edit{3D} object memory.} Task-relevant objects detected in $I_t$ lift to metric coordinates \edit{in the same way (central-half median box depth and \eqref{eq:lift})} using time-synchronized robot poses. Each memory record stores a unique identifier, semantic label, BDDL role, 3D centroid $(x,y,h)$, lifecycle status in $\{\textit{seen}, \textit{held}, \textit{placed}, \textit{gone}\}$, and a binary \emph{rough} flag. Because stereo and RGB-D depth variance grows quadratically with range and bounding boxes suffer quantization noise at small scales, sightings beyond $3.0\,\text{m}$ or narrower than $12\,\text{px}$ are flagged as \emph{rough}. A new observation at $p$ merges into an existing \emph{seen} record $e$ sharing the same task role if $\lVert p_{xy}-e_{xy}\rVert_2 < \tau(e,p)$. We stratify $\tau$ by geometric certainty: $\tau=0.80\,\text{m}$ when labels match and either estimate is rough, $\tau=0.45\,\text{m}$ when labels match at close range, and $\tau=0.25\,\text{m}$ when distinct labels share a role at nearly identical coordinates. Rough observations never overwrite precise close-range centroids. Once \act{PICK} succeeds, the grasped record transitions to \emph{held} and any rough duplicate records of the same class are retired (Fig.~\ref{fig:behavior_rollout}).

\textit{Standoff-bridging camera-constrained whole-body IK.} Standard modular pipelines fail at mobile manipulation handoffs due to a geometric mismatch: Nav2 inflates furniture obstacles by $0.10$--$0.20\,\text{m}$ for base safety, whereas 3D grasp synthesis requires clean depth point clouds within $1.10\,\text{m}$ and unobstructed arm reach. Our manipulation adapter bridges this gap in three stages. First, Nav2 navigates to the nearest collision-free cell adjacent to the remembered target, executing up to three intermediate re-localization hops when approaching a rough far-field sighting. Second, close-range re-detection associates bounding boxes by minimum 3D Euclidean distance to the remembered centroid rather than detector confidence, rejecting \act{PICK} candidates displaced by more than $0.50\,\text{m}$ from a close-range prior so nearby distractors cannot hijack execution.

Third, cuRobo~\cite{sundaralingam2023curobo} computes a coordinated whole-body stance inside Nav2's inflation boundary. From a single close-range depth frame, the adapter \edit{removes the target's own pixels (its bounding box within a $0.12\,\text{m}$ depth band around it), drops floor returns below $4\,\text{cm}$ and points farther than $1.40\,\text{m}$ horizontally from the target}, and aggregates occupied $4\,\text{cm}$ voxels containing at least three points into obstacle cuboids $\mathcal{W}_t$\edit{; low cuboids (below $0.45\,\text{m}$) that are not the target's own support are inflated by $0.12\,\text{m}$ to cover the base geometry}. Across $14$ candidate pre-grasp orientations $g_k$ (\edit{six top-down and eight horizontal approaches} at a $6\,\text{cm}$ pre-grasp standoff, or \edit{the six top-down ones} $0.25\,\text{m}$ above receptacles for \act{PLACE}), \edit{cuRobo solves collision-free IK from $24$ seeds} over holonomic base pose $b_q=(x,y,\psi)$, 4-DoF torso joints $\theta_q$ (bounded within $\pm 0.6\,\text{rad}$ of nominal upright posture $\bar\theta$), and 7-DoF arm joints\edit{, returning a solution set $\mathcal{Q}$. The adapter then selects}
\begin{equation}
\begin{aligned}
q^\star = \arg\min_{q\in\mathcal{Q}}\;&
\lVert b_q-b_0\rVert_2
+ 0.2\,\lvert\psi_q-\psi_0\rvert
+ 0.5\sum_{i=1}^{4}\lvert\theta_{q,i}-\bar\theta_i\rvert\\
&+ 0.5\,d_{\mathrm{cam}}(b_q) + \lambda\,\max\!\big(0,\, d_{\mathrm{cam}}(b_q)-1.0\,\text{m}\big)\\
\text{s.t.}\;& \lVert b_q-b_0\rVert_2\le 0.8\,\text{m},\quad
\angle_{\mathrm{cam}}(b_q)\le 40^\circ,\\
& \mathcal{F}(b_q)\cap\mathcal{W}_t^{\mathrm{low}}=\varnothing,\quad
\lVert s(q)-p_{xy}\rVert_2\le 1.0\,\text{m},
\end{aligned}
\label{eq:wbik}
\end{equation}
where $\mathcal{Q}$ contains only solutions with $\mathrm{FK}(q)=g_k$ that avoid $\mathcal{W}_t$ and robot self-collision, \edit{$\mathcal{F}(b_q)$ is the Nav2 base footprint with a $5\,\text{cm}$ margin, $\mathcal{W}_t^{\mathrm{low}}$ the cuboids below base height, and $s(q)$ the shoulder position (checked for \act{PICK} only)}. \edit{The camera range $d_{\mathrm{cam}}$ and view angle $\angle_{\mathrm{cam}}$ are evaluated with the head camera at its current torso configuration transported to $b_q$, since the grasp image is captured before the torso moves.} The objective penalizes base translation, yaw rotation, torso lean, and camera-to-target range $d_{\mathrm{cam}}(b_q)$\edit{, with a steep penalty ($\lambda=5$ for \act{PICK}, $0$ for \act{PLACE}) beyond the $1.0\,\text{m}$ range at which GraspGen-X still receives a dense point cloud. A hard range cutoff left no feasible pose for floor-level targets, so only the $40^\circ$ view cone is enforced strictly}, keeping the target visible for post-approach segmentation and grasp generation. \edit{The base reaches $b_{q^\star}$ in two legs: Nav2 drives to a staging pose $0.40\,\text{m}$ behind it along its heading, outside the inflation ring, and a single IMU-monitored holonomic motion then enters straight along that heading, stopping on tilt or stall and refusing targets more than $100^\circ$ off the current heading, where rear obstacles lack RGB-D coverage. If the base cannot reach $b_{q^\star}$, \eqref{eq:wbik} is re-solved once from the new position; if it still fails, the base stays put and only the torso and arm are planned.} Whenever \eqref{eq:wbik} \edit{yields no solution}, \edit{or the camera remains beyond grasping range at $b_{q^\star}$}, the base advances toward minimum clearance $s_{\min}$ by
\begin{equation}
\Delta = \min\!\big(\lVert p_{xy}-b_{xy}\rVert_2 - s_{\min},\; 0.7\,\text{m} - \Delta_{\mathrm{crept}}\big),
\label{eq:creep}
\end{equation}
capping cumulative forward creep $\Delta_{\mathrm{crept}}$ at $0.7\,\text{m}$ \edit{and stopping $5\,\text{cm}$ short of the first live depth return in the base's swept path. If the target is still out of reach, the grasp is attempted from the closest stance; failed attempts are retried from a viewpoint at least $60^\circ$ around the object before control returns to $\pi$.} Once positioned, SAM~3 segments the nearest object mask within $0.50\,\text{m}$ of $(x,y,h)$ for 6-DoF grasp synthesis via GraspGen-X, with a visual gripper check recovering valid grasps if only post-grasp retraction reports a controller fault. For \act{PLACE}, the adapter lifts the re-detected support center (or top rim for \emph{inside} predicates), opens the gripper, and updates the BDDL checklist.

\subsection{Multi-Stage Pre-Execution Gating and Post-Motion Audit}
\label{sec:verify}

\textit{Verification before, during, and after motion.} Every visual target generated by \act{MOLMO\_POINT} or \act{AI\_SEARCH} traverses three sequential JSON-schema gates that fail open upon parser timeouts. First, a \emph{stale-view guard} compares Gaussian-blurred planning and pointing frames, discarding groundings if residual base or head motion shifted the camera view during inference (bounded at two consecutive retries). Second, a VLM \emph{point verifier} inspects the candidate pixel overlaid on $I_t$ to classify a potential failure mode $m$ (such as hitting glass panes, door frames, walls, or overshooting through portals) and a confidence level $\gamma$, issuing a veto ($\nu=1$) under the asymmetric rule
\begin{equation}
\nu = \begin{cases} 1, & m = \textit{overshoot},\ n_{\mathrm{os}} < N_{\mathrm{os}},\\ \mathbb{I}[\,m \neq \varnothing \wedge \gamma = \textit{high}\,], & \text{otherwise},\end{cases}
\label{eq:veto}
\end{equation}
where $\mathbb{I}[\cdot]$ is the indicator function and $N_{\mathrm{os}}=1$ bounds consecutive overshoot vetoes per step. This asymmetry reflects physical recovery cost: overshooting a doorway forces multi-point turnarounds in narrow corridors, so even low-confidence overshoot flags merit a single conservative re-grounding, whereas slightly conservative short steps require only an incremental forward hop. Vetoed actions return diagnostic feedback $r_t$ prompting constructive re-pointing rather than blind fallback (Fig.~\ref{fig:r2r_rollout}), and approved points pass through a \emph{surface corrector} that projects wall or baseboard hits onto adjacent traversable floor. For \act{MAP} calls, a \emph{map analyzer} crops a $3\times$ magnified patch centered on the segmented robot marker (detailed in \extref{app:marker}) and blocks waypoints that backtrack through already traversed doorways. During navigation, velocity monitors preempt stalled paths. After motion terminates, a \emph{traversal analyzer} audits keyframes from the completed trajectory leg to flag wrong-doorway entries even when Nav2 satisfies its metric goal tolerance, while an asynchronous \emph{approach analyzer} recommends $0.2$--$0.4\,\text{m}$ \act{MOVE\_BACK} retreats whenever tight furniture standoffs obstruct arm workspace.

\section{Experiments}
\label{sec:experiments}

\subsection{Experimental Setup}

\begin{figure*}[t]
\centering
\includegraphics[width=0.94\textwidth,page=1]{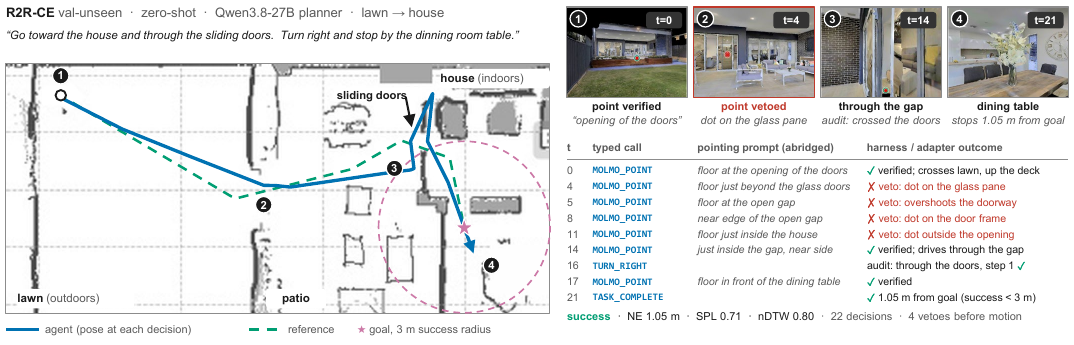}\vspace{-1.0em}
\caption{Pre-execution gating and post-motion trajectory auditing on an unseen R2R-CE outdoor-to-indoor episode with Qwen3.8-27B. \textbf{Left:} Top-down occupancy map shows the executed \sysname trajectory (blue) from the outdoor lawn through sliding glass doors to the dining room goal radius. \textbf{Right:} Keyframe views and runtime trace showing four consecutive pre-motion vetoes ($t=4,5,8,11$) that intercept specular glass hits, door-frame groundings, and a doorway overshoot before physical actuation. Once a valid near-side interior point is approved ($t=14$), the post-motion traversal audit ($t=16$) confirms doorway passage, enabling final arrival $1.05\,\text{m}$ from the goal.}
\label{fig:r2r_rollout}\vspace{-1.5em}
\end{figure*}

\begin{figure*}[t]
\centering
\includegraphics[width=0.99\textwidth,page=2]{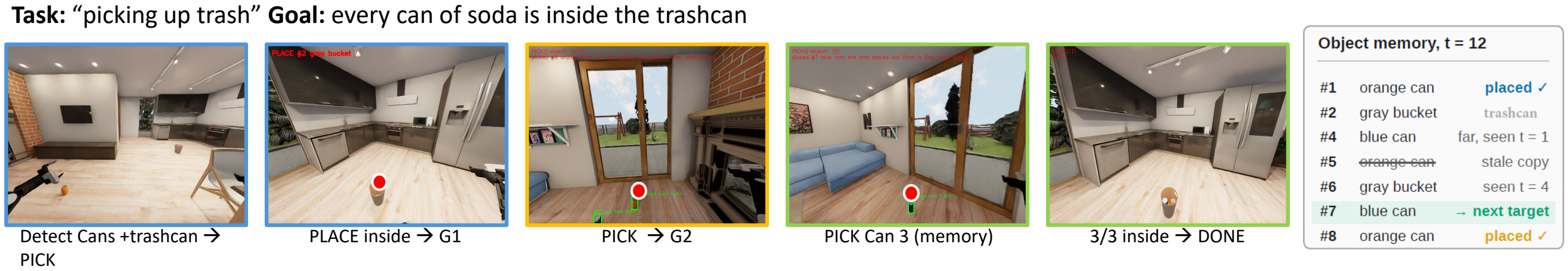}\vspace{-1.0em}
\caption{Zero-shot bimanual mobile manipulation rollout on the R1Pro-adapted \emph{picking up trash} task in OmniGibson. \sysname sequentially detects, grasps, and deposits scattered soda cans inside the ashcan.}
\label{fig:behavior_rollout}\vspace{-2.0em}
\end{figure*}

\textit{Benchmarks and embodiment-adapted tasks.} We evaluate zero-shot continuous vision-language navigation on \emph{R2R-CE}~\cite{krantz2020beyond} in Habitat-sim (Figs.~\ref{fig:r2r_rollout} using the standard 100-episode \texttt{val-unseen} split established by Open-Nav~\cite{qiao2025opennav} and AgenticNav~\cite{li2026agenticnav}. To evaluate long-horizon mobile manipulation, we deploy a bimanual wheeled R1Pro robot across unseen multi-room residences in OmniGibson~\cite{li2024behavior1k} (Fig.~\ref{fig:behavior_rollout}). Standard BEHAVIOR-1K task definitions include object geometries, high shelving, and articulated receptacle predicates that exceed the kinematic workspace of the R1Pro torso-arm chain and parallel-jaw grasping stack. To isolate executive planning, spatial memory, and whole-body standoff control from hardware-infeasible asset geometry, we construct five embodiment-adapted BDDL task specifications grounded in 2025 BEHAVIOR Challenge activities. These span \emph{picking up trash} (task~1), \emph{bringing in wood} (task~15, transporting outdoor garden plywood panels into an interior corridor), and three R1Pro-adapted multi-room tasks: \emph{picking up toys}, \emph{tidying bedroom}, and \emph{assembling gift baskets} (derived from challenge tasks 7, 18, and 26, denoted IDs 53--55, with adjusted object dimensions, bed height, and floor clutter). Each task is evaluated across five randomized initial robot and object configurations in unseen homes.

\textit{Baselines and evaluation metrics.} On R2R-CE (Table~\ref{tab:vlnce}), we benchmark against eight supervised VLN-CE policies and seven zero-shot VLM navigation agents under the unified evaluation protocol of~\cite{li2026agenticnav}. In particular, AgenticNav paired with Qwen3.8-27B provides a controlled, matched-backbone tool-calling baseline that lacks pre-execution visual gating and programmatic spatial memory. In OmniGibson (Table~\ref{tab:behavior_challenge}), we evaluate the official checkpoint of RLC~\cite{larchenko2025rlc}, the demonstration-trained 2025 BEHAVIOR Challenge winning policy built upon $\pi_{0.5}$~\cite{black2025pi05}, across the exact same embodiment-adapted BDDL specifications, house instances, and random seeds executed by \sysname. Across all experiments, \sysname operates strictly zero-shot with identical task-agnostic system prompts, using Qwen3.8-27B~\cite{qwenteam2026qwen38} (plus Gemma~4-26B-A4B~\cite{gemmateam2026gemma4} for sensitivity analysis) on R2R-CE, Claude Opus~5.5 in OmniGibson, and frozen off-the-shelf weights for MolmoPoint-8B, SAM~3, and GraspGen-X. Navigation performance is measured by Success Rate (SR, stopping within $3.0\,\text{m}$ of the goal), Success weighted by Path Length (SPL), Oracle Success Rate (OSR), normalized Dynamic Time Warping (nDTW), and Navigation Error (NE, in meters). Mobile manipulation is evaluated using the official BEHAVIOR benchmark partial-completion q-score, defined as the fraction of BDDL goal predicates satisfied upon episode termination.

\subsection{Zero-Shot Vision-Language Navigation}

\begin{table}[t]
\centering
\caption{Zero-shot and supervised navigation results on R2R-CE \texttt{val-unseen} (100-episode split).}
\label{tab:vlnce}
\footnotesize
\begin{threeparttable}\footnotesize
\resizebox{\columnwidth}{!}{%
\footnotesize
\setlength{\tabcolsep}{2.6pt}
\begin{tabular}{@{}l||ccccc@{}}
\toprule\footnotesize
\textbf{Method} & \textbf{SR}$\uparrow$ & \textbf{SPL}$\uparrow$ & \textbf{OSR}$\uparrow$ & \textbf{nDTW}$\uparrow$ & \textbf{NE (m)}$\downarrow$ \\
\midrule
\rowcolor{gray!15}
\multicolumn{6}{@{}l}{\textit{VLN-CE with supervised learning}} \\
\quad CMA~\cite{hong2022bridging}            & 37 & 32.17 & 45 & 50.77 & 6.92 \\
\quad StreamVLN$^{\ast}$~\cite{wei2026streamvln} & 47 & 41.31 & 58 & 58.86 & 5.72 \\
\quad RecBERT~\cite{hong2022bridging}        & 48 & 43.22 & 57 & 54.81 & 5.80 \\
\quad NaVILA$^{\ast}$~\cite{cheng2025navila}     & 49 & 44.22 & 60 & 59.83 & 6.36 \\
\quad ETPNav~\cite{an2025etpnav}             & 58 & 52.19 & 63 & 61.16 & 5.16 \\
\quad BEVBert~\cite{an2023bevbert}           & 60 & 53.41 & 64 & 61.40 & 5.13 \\
\quad AwareVLN$^{\ast}$~\cite{guo2026awarevln}   & 63 & 56.34 & \textbf{79} & 65.11 & 4.37 \\
\quad LightNav-0$^{\ast}$~\cite{wang2026lightnav} & \textbf{67} & \textbf{62.71} & 72 & \textbf{66.80} & \textbf{4.03} \\
\midrule
\rowcolor{gray!15}
\multicolumn{6}{@{}l}{\textit{Zero-shot VLN-CE}} \\
\multicolumn{6}{@{}l}{\hspace{0.4em}\textit{VLM backbone: GPT-5.5}} \\
\quad SmartWay$^{\ast}$~\cite{shi2025smartway}   & 44 & 35.04 & 60 & 58.64 & \textbf{5.16} \\
\quad AgenticNav~\cite{li2026agenticnav}     & \textbf{55} & \textbf{48.41} & \textbf{65} & \textbf{63.41} & 5.19 \\
\midrule
\multicolumn{6}{@{}l}{\hspace{0.4em}\textit{VLM backbone: Gemini-2.5-Pro}} \\
\quad Open-Nav$^{\ast}$~\cite{qiao2025opennav}   & 27 & 23.22 & 32 & 54.51 & 6.46 \\
\quad EvoNav$^{\ddagger}$~\cite{dai2026evonav} & 43 & 37.77 & 51 & 62.38 & 5.04 \\
\quad SmartWay$^{\ast}$~\cite{shi2025smartway}   & 52 & 41.70 & 62 & 62.10 & 5.28 \\
\quad AgenticNav~\cite{li2026agenticnav}     & \textbf{58} & \textbf{42.91} & \textbf{76} & \textbf{63.49} & \textbf{5.00} \\
\midrule
\multicolumn{6}{@{}l}{\hspace{0.4em}\textit{VLM backbone: Gemini-3.7-Flash}} \\
\quad CA-Nav$^{\ast}$~\cite{chen2025canav}       & 23 & 8.46  & 47 & 13.84 & 7.82 \\
\quad HSGM$^{\ast}$~\cite{li2026hsgm}            & 26 & 21.47 & 31 & 54.51 & 6.16 \\
\quad Open-Nav$^{\ast}$~\cite{qiao2025opennav}   & 31 & 24.93 & 40 & 52.02 & 6.41 \\
\quad LaViRA$^{\ast}$~\cite{ding2026lavira}      & 38 & 31.71 & 49 & 55.69 & 5.52 \\
\quad SmartWay$^{\ast}$~\cite{shi2025smartway}   & 54 & 47.95 & 60 & 65.93 & 4.68 \\
\midrule
\multicolumn{6}{@{}l}{\hspace{0.4em}\textit{VLM backbone: DeepSeek-V4-Flash Vision-Exp}} \\
\quad AgenticNav~\cite{li2026agenticnav}     & 49 & 36.48 & 64 & 61.18 & 5.67 \\
\midrule
\multicolumn{6}{@{}l}{\hspace{0.4em}\textit{VLM backbone: Qwen3.8-27B}} \\
\quad AgenticNav~\cite{li2026agenticnav}     & 48 & 33.57 & \textbf{72} & \textbf{61.58} & 5.65 \\
\quad \textbf{\sysname (ours)}$^{\dagger}$   & \textbf{63} & \textbf{43.80} & \textbf{72} & 56.40 & \textbf{4.33} \\
\bottomrule
\end{tabular}%
}
\begin{tablenotes}[flushleft]\scriptsize
\item $\ast$: Reproduced in~\cite{li2026agenticnav} under matched backbones. $\ddagger$: Uses cross-episode experience retrieval. $\dagger$: Uses MolmoPoint-8B~\cite{clark2026molmopoint} for 2D pointing. Bold marks group best.
\end{tablenotes}
\end{threeparttable}\vspace{-2.0em}
\end{table}

Table~\ref{tab:vlnce} shows that when holding the Qwen3.8-27B planner fixed, \sysname raises SR from 48.0\% to 63.0\%, boosts SPL from 33.57 to 43.80, and lowers mean stopping error (NE) from $5.65\,\text{m}$ to $4.33\,\text{m}$ relative to AgenticNav. Despite using zero in-domain navigation training, \sysname matches the supervised AwareVLN policy (63.0\% SR) and surpasses supervised StreamVLN, NaVILA, ETPNav, and BEVBert. It also outperforms every zero-shot baseline across larger proprietary VLM backbones, beating AgenticNav with GPT-5.5 by 8.0\% points and Gemini-2.5-Pro by 5.0\% points.

Crucially, this 15.0\% point improvement over matched-backbone AgenticNav does not stem merely from MolmoPoint visual grounding. Every ablated configuration in Table~\ref{tab:ablation_r2r} retains MolmoPoint, yet disabling any single harness verification or memory mechanism reduces SR to between 28.0\% and 39.0\%. Comparing OSR and SR further illuminates how the harness improves reliability. Both Qwen3.8-27B agents reach the $3.0\,\text{m}$ goal vicinity in 72.0\% of episodes (OSR), meaning both planners infer comparable coarse routes. However, \sysname successfully terminates inside the goal zone on 63 of those 72 passages (87.5\%), whereas AgenticNav converts only 48 of 72 (66.7\%) due to unscreened doorway overshoots and premature stops (Fig.~\ref{fig:r2r_rollout}). This closed-loop recovery introduces a deliberate trade-off in reference-path alignment, lowering overall nDTW from 61.58 to 56.40 when local detours or recovery maneuvers occur. Specifically, the 30 episodes involving at least one pre-motion point veto average 43.1 nDTW compared with 62.1 across the remaining 70 episodes, while the 8 episodes triggering spatial loop warnings average 25.5 nDTW. Across the 68 episodes requiring neither intervention, \sysname achieves a mean nDTW of 63.3, confirming that executive gating sacrifices strict trajectory mimicry only when recovering from imminent execution failures.

\subsection{Mobile Manipulation on Embodiment-Adapted Tasks}

\begin{table}[t]
\centering
\caption{Mean partial-completion q-scores on embodiment-adapted OmniGibson household tasks.}
\label{tab:behavior_challenge}
\footnotesize
\setlength{\tabcolsep}{4pt}
\begin{threeparttable}
\begin{tabular}{@{}clcc@{}}
\toprule
 & & & \sysname (ours) \\
ID & Adapted Household Task & RLC~\cite{larchenko2025rlc} & Claude Opus 5.5 \\
\midrule
1  & picking up trash              & 0.600 & \textbf{0.867} \\
15 & bringing in wood$^{\ast}$        & 0.200 & \textbf{0.533} \\
53 & picking up toys$^{\ast}$         & 0.250 & \textbf{0.850} \\
54 & tidying bedroom$^{\ast}$         & 0.132 & \textbf{0.465}\\
55 & assembling gift baskets$^{\ast}$ & 0.150 & \textbf{0.650} \\
\midrule
\multicolumn{2}{@{}l}{Mean over tasks (\%)} & 26.6 & \textbf{67.3} \\
\bottomrule
\end{tabular}
\begin{tablenotes}[flushleft]\scriptsize
\item $^{\ast}$Custom R1Pro-compatible BDDL tasks with modified placements in task~15 and taller objects, smaller bed, and reduced clutter in tasks 53--55 (grounded in challenge tasks 7, 18, and 26). RLC is evaluated on identical instances.
\end{tablenotes}
\end{threeparttable}
\end{table}

Table~\ref{tab:behavior_challenge} reports partial-completion q-scores comparing zero-shot \sysname against demonstration-trained RLC across the five R1Pro-adapted household tasks. \sysname outperforms RLC on all five activities, elevating the cross-task mean q-score from 26.6\% to 67.3\% (+40.7 \% points). Even on \emph{picking up trash} (task~1), whose object assets and scene distribution closely match RLC's demonstration training set, \sysname improves mean q-score from 0.600 to 0.867 by maintaining range-aware 3D object memory across room sweeps so distant cans are neither forgotten nor double-counted (Fig.~\ref{fig:behavior_rollout}). When evaluated on tasks 15 and 53--55, where modified object heights, bed dimensions, and initial placements shift visual observations away from training trajectories, RLC degrades sharply to 0.132--0.250. In contrast, solving visibility-constrained whole-body IK \eqref{eq:wbik} and online depth-based grasp synthesis allows \sysname to adapt zero-shot to altered support geometries, reaching 0.850 on \emph{picking up toys} and 0.650 on \emph{assembling gift baskets}. Multi-room transport tasks such as \emph{tidying bedroom} (0.465) and \emph{bringing in wood} (0.533) remain the most challenging regimes for both systems, as repeated pick-carry-place cycles compound slip and doorway clearance errors.

\begin{table}[t]
\centering
\caption{Planner backbone sensitivity on R2R-CE \texttt{val-unseen}.}\vspace{-1.0em}
\label{tab:backbone_r2r}
\footnotesize
\setlength{\tabcolsep}{4pt}
\begin{tabular}{@{}lccccc@{}}
\toprule
VLM Backbone & SR$\uparrow$ & SPL$\uparrow$ & OSR$\uparrow$ & nDTW$\uparrow$ & NE (m)$\downarrow$ \\
\midrule
Gemma~4-26B-A4B & 24 & 15.90 & 40 & 36.20 & 7.66 \\
Qwen3.8-27B     & \textbf{63} & \textbf{43.80} & \textbf{72} & \textbf{56.40} & \textbf{4.33} \\
\bottomrule
\end{tabular}\vspace{-1.0em}
\end{table}

\begin{table}[t]
\centering
\caption{Leave-one-out runtime ablations on R2R-CE \texttt{val-unseen} (Qwen3.8-27B).}\vspace{-1.0em}
\label{tab:ablation_r2r}
\footnotesize
\setlength{\tabcolsep}{6pt}
\begin{tabular}{@{}lcc@{}}
\toprule
Variant & SR$\uparrow$ & SPL$\uparrow$ \\
\midrule
\textbf{\sysname (ours), Qwen3.8-27B (Full)} & \textbf{63} & \textbf{43.80} \\
\midrule
w/o point verification & 39 & 29.96 \\
w/o visit memory       & 32 & 24.10 \\
w/o traversal audit    & 28 & 20.40 \\
w/o backup tool (\act{MOVE\_BACK}) & 39 & 29.60 \\
w/o map analysis       & 38 & 29.80 \\
\bottomrule
\end{tabular}\vspace{-1.0em}
\end{table}

\subsection{Component Ablations and Backbone Sensitivity} Leave-one-out ablations on R2R-CE (Table~\ref{tab:ablation_r2r}) demonstrate that every executive module is critical to system performance, with individual removals costing between 24.0 and 35.0 \% points of SR. Removing the post-motion traversal audit induces the steepest drop (from 63.0\% to 28.0\%), confirming that Nav2 arrival checks alone fail to catch entries into adjacent wrong doorways. Disabling spatial visit memory lowers SR to 32.0\% due to repetitive hallway oscillation and redundant scans, whereas removing pre-motion point verification, the \act{MOVE\_BACK} recovery primitive, or zoomed map analysis reduces SR to 38.0\%--39.0\%. Finally, Table~\ref{tab:backbone_r2r} verifies architectural substitutability (\textit{R4}): replacing Qwen3.8-27B with Gemma~4-26B-A4B requires zero changes to harness code or prompts, yet lowers OSR from 72.0\% to 40.0\% and SR from 63.0\% to 24.0\%. Thus, while executive gating and externalized memory substantially curb grounding and state-tracking failures, overall task reachability remains bounded by the instruction-following capacity of the stateless planner.

\subsection{Limitations}

Several limitations remain for future investigation. First, \sysname assumes a pre-built metric occupancy map with one-time room annotations and abstracts multi-floor stair climbing in simulation. Second, multi-second VLM inference latencies preclude high-rate reactive control in dynamic crowds, and VLM-based verification gates act as empirical semantic filters rather than formal control-theoretic safety certificates, leaving room for correlated blind spots when planner and verifier share model families. Third, pre-execution gating is currently semantic for navigation but primarily geometric for manipulation as bounded search cannot yet open closed articulated cabinets or drawers.

\section{Conclusion}

We presented \sysname, a verify-before-commit executive runtime harness that decouples stateless VLM planning from stateful spatial memory, visual grounding verification, and whole-body metric control. By unifying typed semantic adapters, outcome-driven state updates, visibility-constrained whole-body IK, and multi-stage execution audits, \sysname improves zero-shot R2R-CE navigation success by 15.0\% points over a matched-backbone tool-calling baseline and elevates mean partial-completion q-scores by 40.7\% points over demonstration-trained RLC across five embodiment-adapted mobile manipulation tasks. Future work will distill lightweight local gate models to achieve sub-second verification latency, deploy \sysname on physical bimanual mobile hardware, and extend pre-commit visual auditing to articulated, contact-rich manipulation.

\bibliographystyle{IEEEtran}
\bibliography{references}

@inproceedings{brohan2023rt2,
  author    = {Brianna Zitkovich and Tianhe Yu and Sichun Xu and Peng Xu and Ted Xiao and Fei Xia and Jialin Wu and Paul Wohlhart and Stefan Welker and Ayzaan Wahid and Quan Vuong and Vincent Vanhoucke and Huong Tran and Radu Soricut and Anikait Singh and Jaspiar Singh and Pierre Sermanet and Pannag R. Sanketi and Grecia Salazar and Michael S. Ryoo and Krista Reymann and Kanishka Rao and Karl Pertsch and Igor Mordatch and Henryk Michalewski and Yao Lu and Sergey Levine and Lisa Lee and Tsang-Wei Edward Lee and Isabel Leal and Yuheng Kuang and Dmitry Kalashnikov and Ryan Julian and Nikhil J. Joshi and Alex Irpan and Brian Ichter and Jasmine Hsu and Alexander Herzog and Karol Hausman and Keerthana Gopalakrishnan and Chuyuan Fu and Pete Florence and Chelsea Finn and Kumar Avinava Dubey and Danny Driess and Tianli Ding and Krzysztof Marcin Choromanski and Xi Chen and Yevgen Chebotar and Justice Carbajal and Noah Brown and Anthony Brohan and Montserrat Gonzalez Arenas and Kehang Han},
  title     = {{RT-2}: Vision-Language-Action Models Transfer Web Knowledge to Robotic Control},
  booktitle = {Proceedings of the 7th Conference on Robot Learning},
  series    = {Proceedings of Machine Learning Research},
  volume    = {229},
  pages     = {2165--2183},
  publisher = {PMLR},
  year      = {2023},
  url       = {https://proceedings.mlr.press/v229/zitkovich23a.html}
}

@inproceedings{kim2024openvla,
  author    = {Moo Jin Kim and Karl Pertsch and Siddharth Karamcheti and Ted Xiao and Ashwin Balakrishna and Suraj Nair and Rafael Rafailov and Ethan P. Foster and Pannag R. Sanketi and Quan Vuong and Thomas Kollar and Benjamin Burchfiel and Russ Tedrake and Dorsa Sadigh and Sergey Levine and Percy Liang and Chelsea Finn},
  title     = {{OpenVLA}: An Open-Source Vision-Language-Action Model},
  booktitle = {Proceedings of the 8th Conference on Robot Learning},
  series    = {Proceedings of Machine Learning Research},
  volume    = {270},
  pages     = {2679--2713},
  publisher = {PMLR},
  year      = {2025},
  url       = {https://proceedings.mlr.press/v270/kim25c.html}
}

@inproceedings{black2025pi05,
  author    = {Kevin Black and Noah Brown and James Darpinian and Karan Dhabalia and Danny Driess and Adnan Esmail and Michael Robert Equi and Chelsea Finn and Niccolo Fusai and Manuel Y. Galliker and Dibya Ghosh and Lachy Groom and Karol Hausman and Brian Ichter and Szymon Jakubczak and Tim Jones and Liyiming Ke and Devin LeBlanc and Sergey Levine and Adrian Li-Bell and Mohith Mothukuri and Suraj Nair and Karl Pertsch and Allen Z. Ren and Lucy Xiaoyang Shi and Laura Smith and Jost Tobias Springenberg and Kyle Stachowicz and James Tanner and Quan Vuong and Homer Walke and Anna Walling and Haohuan Wang and Lili Yu and Ury Zhilinsky},
  title     = {{$\pi_{0.5}$: A Vision-Language-Action Model with Open-World Generalization}},
  booktitle = {Proceedings of the 9th Conference on Robot Learning},
  series    = {Proceedings of Machine Learning Research},
  volume    = {305},
  pages     = {17--40},
  publisher = {PMLR},
  year      = {2025},
  url       = {https://proceedings.mlr.press/v305/black25a.html}
}

@article{wen2025tinyvla,
  author  = {Junjie Wen and Yichen Zhu and Jinming Li and Minjie Zhu and Zhibin Tang and Kun Wu and Zhiyuan Xu and Ning Liu and Ran Cheng and Chaomin Shen and Yaxin Peng and Feifei Feng and Jian Tang},
  title   = {{TinyVLA}: Toward Fast, Data-Efficient Vision-Language-Action Models for Robotic Manipulation},
  journal = {IEEE Robotics and Automation Letters},
  volume  = {10},
  number  = {4},
  pages   = {3988--3995},
  month   = apr,
  year    = {2025},
  doi     = {10.1109/LRA.2025.3544909},
  url     = {https://doi.org/10.1109/LRA.2025.3544909}
}

@inproceedings{cheng2025navila,
  author    = {An-Chieh Cheng and Yandong Ji and Zhaojing Yang and Zaitian Gongye and Xueyan Zou and Jan Kautz and Erdem B{\i}y{\i}k and Hongxu Yin and Sifei Liu and Xiaolong Wang},
  title     = {{NaVILA}: Legged Robot Vision-Language-Action Model for Navigation},
  booktitle = {Proceedings of Robotics: Science and Systems},
  address   = {Los Angeles, CA, USA},
  month     = jun,
  year      = {2025},
  doi       = {10.15607/RSS.2025.XXI.018},
  url       = {https://www.roboticsproceedings.org/rss21/p018.html}
}

@article{wei2026streamvln,
  author        = {Meng Wei and Chenyang Wan and Xiqian Yu and Tai Wang and Yuqiang Yang and Xiaohan Mao and Chenming Zhu and Wenzhe Cai and Hanqing Wang and Yilun Chen and Xihui Liu and Jiangmiao Pang},
  title         = {{StreamVLN}: Streaming Vision-and-Language Navigation via {SlowFast} Context Modeling},
  journal       = {arXiv preprint arXiv:2507.05240},
  year          = {2025},
  eprint        = {2507.05240},
  archiveprefix = {arXiv},
  primaryclass  = {cs.CV},
  doi           = {10.48550/arXiv.2507.05240},
  url           = {https://arxiv.org/abs/2507.05240}
}

@article{wei2026dualvln,
  author        = {Meng Wei and Chenyang Wan and Jiaqi Peng and Xiqian Yu and Yuqiang Yang and Delin Feng and Wenzhe Cai and Chenming Zhu and Tai Wang and Jiangmiao Pang and Xihui Liu},
  title         = {Ground Slow, Move Fast: A Dual-System Foundation Model for Generalizable Vision-and-Language Navigation},
  journal       = {arXiv preprint arXiv:2512.08186},
  year          = {2025},
  eprint        = {2512.08186},
  archiveprefix = {arXiv},
  primaryclass  = {cs.CV},
  doi           = {10.48550/arXiv.2512.08186},
  url           = {https://arxiv.org/abs/2512.08186}
}

@article{buoso2025select2plan,
  author  = {Davide Buoso and Luke Robinson and Giuseppe Averta and Philip Torr and Tim Franzmeyer and Daniele De Martini},
  title   = {{Select2Plan}: Training-Free {ICL}-Based Planning Through {VQA} and Memory Retrieval},
  journal = {IEEE Robotics and Automation Letters},
  volume  = {10},
  number  = {11},
  pages   = {11267--11274},
  month   = nov,
  year    = {2025},
  doi     = {10.1109/LRA.2025.3606790},
  url     = {https://doi.org/10.1109/LRA.2025.3606790}
}

@article{li2026agenticnav,
  author        = {Yijian Li and Changze Li and Han Zheng and Jiyuan Cai and Tong Qin and Ming Yang},
  title         = {{AgenticNav}: Zero-Shot Vision-and-Language Navigation as a Tool-Calling Harness},
  journal       = {arXiv preprint arXiv:2606.10577},
  year          = {2026},
  eprint        = {2606.10577},
  archiveprefix = {arXiv},
  primaryclass  = {cs.RO},
  doi           = {10.48550/arXiv.2606.10577},
  url           = {https://arxiv.org/abs/2606.10577}
}

@article{yan2025dovsg,
  author  = {Zhijie Yan and Shufei Li and Zuoxu Wang and Lixiu Wu and Han Wang and Jun Zhu and Lijiang Chen and Jihong Liu},
  title   = {Dynamic Open-Vocabulary 3D Scene Graphs for Long-Term Language-Guided Mobile Manipulation},
  journal = {IEEE Robotics and Automation Letters},
  volume  = {10},
  number  = {5},
  pages   = {4252--4259},
  month   = may,
  year    = {2025},
  doi     = {10.1109/LRA.2025.3547643},
  url     = {https://doi.org/10.1109/LRA.2025.3547643}
}

@article{gong2026ascent,
  author  = {Zeying Gong and Rong Li and Tianshuai Hu and Ronghe Qiu and Lingdong Kong and Lingfeng Zhang and Guoyang Zhao and Yiyi Ding and Junwei Liang},
  title   = {Stairway to Success: An Online Floor-Aware Zero-Shot Object-Goal Navigation Framework via {LLM}-Driven Coarse-to-Fine Exploration},
  journal = {IEEE Robotics and Automation Letters},
  volume  = {11},
  number  = {3},
  pages   = {2943--2950},
  month   = mar,
  year    = {2026},
  doi     = {10.1109/LRA.2026.3655265},
  url     = {https://doi.org/10.1109/LRA.2026.3655265}
}

@article{zhang2025apexnav,
  author  = {Mingjie Zhang and Yuheng Du and Chengkai Wu and Jinni Zhou and Zhenchao Qi and Jun Ma and Boyu Zhou},
  title   = {{ApexNav}: An Adaptive Exploration Strategy for Zero-Shot Object Navigation with Target-Centric Semantic Fusion},
  journal = {IEEE Robotics and Automation Letters},
  volume  = {10},
  number  = {11},
  pages   = {11530--11537},
  month   = nov,
  year    = {2025},
  doi     = {10.1109/LRA.2025.3606388},
  url     = {https://doi.org/10.1109/LRA.2025.3606388}
}

@inproceedings{yuan2024robopoint,
  author    = {Wentao Yuan and Jiafei Duan and Valts Blukis and Wilbert Pumacay and Ranjay Krishna and Adithyavairavan Murali and Arsalan Mousavian and Dieter Fox},
  title     = {{RoboPoint}: A Vision-Language Model for Spatial Affordance Prediction in Robotics},
  booktitle = {Proceedings of the 8th Conference on Robot Learning},
  series    = {Proceedings of Machine Learning Research},
  volume    = {270},
  pages     = {4005--4020},
  publisher = {PMLR},
  year      = {2025},
  url       = {https://proceedings.mlr.press/v270/yuan25c.html}
}

@inproceedings{hong2022bridging,
  author    = {Yicong Hong and Zun Wang and Qi Wu and Stephen Gould},
  title     = {Bridging the Gap Between Learning in Discrete and Continuous Environments for Vision-and-Language Navigation},
  booktitle = {Proceedings of the IEEE/CVF Conference on Computer Vision and Pattern Recognition (CVPR)},
  year      = {2022}
}

@inproceedings{krantz2020beyond,
  author    = {Jacob Krantz and Erik Wijmans and Arjun Majumdar and Dhruv Batra and Stefan Lee},
  title     = {Beyond the Nav-Graph: Vision-and-Language Navigation in Continuous Environments},
  booktitle = {Proceedings of the European Conference on Computer Vision (ECCV)},
  year      = {2020}
}

@article{an2025etpnav,
  author  = {Dong An and others},
  title   = {{ETPNav}: Evolving Topological Planning for Vision-Language Navigation in Continuous Environments},
  journal = {IEEE Transactions on Pattern Analysis and Machine Intelligence},
  volume  = {47},
  number  = {7},
  year    = {2025}
}

@inproceedings{an2023bevbert,
  author    = {Dong An and others},
  title     = {{BEVBert}: Multimodal Map Pre-training for Language-guided Navigation},
  booktitle = {Proceedings of the IEEE/CVF International Conference on Computer Vision (ICCV)},
  year      = {2023}
}

@inproceedings{guo2026awarevln,
  author    = {W. Guo and others},
  title     = {{AwareVLN}: Reasoning with Self-Awareness for Vision-Language Navigation},
  booktitle = {Proceedings of the IEEE/CVF Conference on Computer Vision and Pattern Recognition (CVPR)},
  pages     = {4065--4075},
  year      = {2026}
}

@article{wang2026lightnav,
  author        = {S. Wang and others},
  title         = {{LightNav-0}: Eliciting {VLM} Spatial Intelligence for Generalist Embodied Navigation},
  journal       = {arXiv preprint arXiv:2608.30935},
  year          = {2026},
  eprint        = {2608.30935},
  archiveprefix = {arXiv}
}

@inproceedings{shi2025smartway,
  author    = {X. Shi and others},
  title     = {{SmartWay}: Enhanced Waypoint Prediction and Backtracking for Zero-Shot Vision-and-Language Navigation},
  booktitle = {2025 IEEE/RSJ International Conference on Intelligent Robots and Systems (IROS)},
  year      = {2025}
}

@inproceedings{qiao2025opennav,
  author    = {Y. Qiao and others},
  title     = {{Open-Nav}: Exploring Zero-Shot Vision-and-Language Navigation in Continuous Environment with Open-Source {LLMs}},
  booktitle = {2025 IEEE International Conference on Robotics and Automation (ICRA)},
  year      = {2025}
}

@inproceedings{dai2026evonav,
  author    = {G. Dai and others},
  title     = {History to Future: Evolving Agent with Experience and Thought for Zero-Shot Vision-and-Language Navigation},
  booktitle = {Proceedings of the IEEE/CVF Conference on Computer Vision and Pattern Recognition (CVPR)},
  year      = {2026}
}

@article{chen2025canav,
  author  = {K. Chen and others},
  title   = {Constraint-Aware Zero-Shot Vision-Language Navigation in Continuous Environments},
  journal = {IEEE Transactions on Pattern Analysis and Machine Intelligence},
  volume  = {47},
  number  = {11},
  pages   = {10441--10456},
  year    = {2025}
}

@inproceedings{li2026hsgm,
  author    = {K. Li and others},
  title     = {Bridging the {2D}-{3D} Gap: A Hierarchical Semantic-Geometric Map for Vision Language Navigation},
  booktitle = {Proceedings of the IEEE/CVF Conference on Computer Vision and Pattern Recognition (CVPR)},
  pages     = {15243--15252},
  year      = {2026}
}

@inproceedings{ding2026lavira,
  author    = {H. Ding and others},
  title     = {{LaViRA}: Language-Vision-Robot Actions Translation for Zero-Shot Vision Language Navigation in Continuous Environments},
  booktitle = {2026 IEEE International Conference on Robotics and Automation (ICRA)},
  year      = {2026}
}

@article{gemini2025robotics15,
  title   = {{Gemini Robotics} 1.5: Pushing the Frontier of Generalist Robots with Advanced Embodied Reasoning, Thinking, and Motion Transfer},
  author  = {{Gemini Robotics Team}},
  journal = {arXiv preprint arXiv:2510.03342},
  year    = {2025}
}

@article{zhou2025liberopro,
  title   = {{LIBERO-PRO}: Towards Robust and Fair Evaluation of Vision-Language-Action Models Beyond Memorization},
  author  = {Xueyang Zhou and Yangming Xu and Guiyao Tie and Yongchao Chen and Guowen Zhang and Duanfeng Chu and Pan Zhou and Lichao Sun},
  journal = {arXiv preprint arXiv:2510.03827},
  year    = {2025}
}

@inproceedings{fei2026liberoplus,
  title     = {{LIBERO-Plus}: A Progressive Robustness Benchmark for Visual-Language-Action Models},
  author    = {Senyu Fei and Siyin Wang and Junhao Shi and Zihao Dai and Jikun Cai and Pengfang Qian and others},
  booktitle = {Proc. IEEE/CVF Conf. Comput. Vis. Pattern Recognit. (CVPR)},
  year      = {2026}
}

@inproceedings{fan2025longvla,
  title     = {{Long-VLA}: Unleashing Long-Horizon Capability of Vision Language Action Model for Robot Manipulation},
  author    = {Yiguo Fan and Shuanghao Bai and Xinyang Tong and Pengxiang Ding and Yuyang Zhu and Hongchao Lu and others},
  booktitle = {Proc. Conf. Robot Learn. (CoRL)},
  pages     = {2018--2037},
  year      = {2025}
}

@article{qu2025comet,
  title   = {Openpi Comet: Competition Solution for 2025 {BEHAVIOR} Challenge},
  author  = {Delin Qu and Qizhi Chen and Shangkun Sun and Zhaoshuo Li and Yu-Wei Chao and Xiaohui Zeng and others},
  journal = {arXiv preprint arXiv:2512.10071},
  year    = {2025}
}

@inproceedings{ahn2022saycan,
  title     = {Do As {I} Can, Not As {I} Say: Grounding Language in Robotic Affordances},
  author    = {Michael Ahn and Anthony Brohan and Noah Brown and Yevgen Chebotar and Omar Cortes and Byron David and others},
  booktitle = {Proc. Conf. Robot Learn. (CoRL)},
  pages     = {287--318},
  year      = {2022}
}

@inproceedings{liang2023codeaspolicies,
  title     = {Code as Policies: Language Model Programs for Embodied Control},
  author    = {Jacky Liang and Wenlong Huang and Fei Xia and Peng Xu and Karol Hausman and Brian Ichter and Pete Florence and Andy Zeng},
  booktitle = {Proc. IEEE Int. Conf. Robot. Autom. (ICRA)},
  year      = {2023}
}

@inproceedings{shah2025bumble,
  title     = {{BUMBLE}: Unifying Reasoning and Acting with Vision-Language Models for Building-wide Mobile Manipulation},
  author    = {Rutav Shah and Albert Yu and Yifeng Zhu and Yuke Zhu and Roberto Mart{\'i}n-Mart{\'i}n},
  booktitle = {Proc. IEEE Int. Conf. Robot. Autom. (ICRA)},
  year      = {2025}
}

@inproceedings{yang2024sweagent,
  title     = {{SWE-agent}: Agent-Computer Interfaces Enable Automated Software Engineering},
  author    = {John Yang and Carlos E. Jimenez and Alexander Wettig and Kilian Lieret and Shunyu Yao and Karthik Narasimhan and Ofir Press},
  booktitle = {Proc. Adv. Neural Inf. Process. Syst. (NeurIPS)},
  year      = {2024}
}

@inproceedings{wang2024codeact,
  title     = {Executable Code Actions Elicit Better {LLM} Agents},
  author    = {Xingyao Wang and Yangyi Chen and Lifan Yuan and Yizhe Zhang and Yunzhu Li and Hao Peng and Heng Ji},
  booktitle = {Proc. Int. Conf. Mach. Learn. (ICML)},
  year      = {2024}
}

@article{lou2026autoharness,
  title   = {{AutoHarness}: Improving {LLM} Agents by Automatically Synthesizing a Code Harness},
  author  = {Xinghua Lou and Miguel L{\'a}zaro-Gredilla and Antoine Dedieu and Carter Wendelken and Wolfgang Lehrach and Kevin P. Murphy},
  journal = {arXiv preprint arXiv:2603.03329},
  year    = {2026}
}

@article{wang2026thea,
  title   = {Towards the Harness of Embodied Agents},
  author  = {Qi Wang and Tianyi Wang and Chengyang Li and Shikun Ban and Yurun Chen and Yizhong Ge and Jason Qin and Chengtai Li and Wentao Zhu},
  journal = {arXiv preprint arXiv:2608.11246},
  year    = {2026}
}

@article{chen2026harnessvln,
  title   = {{HarnessVLN}: Unifying Training-Free Embodied Navigation through an Agent Harness},
  author  = {Yang Chen and Lirong Che and Zhenyu Huang and Wenbo Fu and Chuang Wang and Xu Cao and others},
  journal = {arXiv preprint arXiv:2609.15195},
  year    = {2026}
}

@article{chen2026showharness,
  title   = {{Show-Harness}: Just a {VLM} Agent Can Play Robots},
  author  = {Yanzhe Chen and Zechen Bai and Zhijun Cao and Wenzheng Zeng and Kevin Qinghong Lin and Yiqi Lin and others},
  journal = {arXiv preprint arXiv:2609.10522},
  year    = {2026}
}

@article{qu2026roboharness,
  title   = {{RoboHarness}: A Simple Harness Outperforms {VLA} and World Action Models},
  author  = {Bince Qu and Wei Chen and Bo Zhang},
  journal = {arXiv preprint arXiv:2610.14018},
  year    = {2026}
}

@article{ravichandran2026roboguard,
  title   = {Safety Guardrails for {LLM}-Enabled Robots},
  author  = {Zachary Ravichandran and Alexander Robey and Vijay Kumar and George J. Pappas and Hamed Hassani},
  journal = {IEEE Robot. Autom. Lett.},
  year    = {2026},
  note    = {to appear; arXiv:2503.07885}
}

@article{honerkamp2024momallm,
  title   = {Language-Grounded Dynamic Scene Graphs for Interactive Object Search with Mobile Manipulation},
  author  = {Daniel Honerkamp and Martin B{\"u}chner and Fabien Despinoy and Tim Welschehold and Abhinav Valada},
  journal = {IEEE Robot. Autom. Lett.},
  volume  = {9},
  number  = {10},
  pages   = {8298--8305},
  year    = {2024},
  doi     = {10.1109/LRA.2024.3441495}
}

@inproceedings{liu2023reflect,
  title     = {{REFLECT}: Summarizing Robot Experiences for Failure Explanation and Correction},
  author    = {Zeyi Liu and Arpit Bahety and Shuran Song},
  booktitle = {Proc. Conf. Robot Learn. (CoRL)},
  pages     = {3468--3484},
  year      = {2023}
}

@inproceedings{guo2024doremi,
  title     = {{DoReMi}: Grounding Language Model by Detecting and Recovering from Plan-Execution Misalignment},
  author    = {Yanjiang Guo and Yen-Jen Wang and Lihan Zha and Jianyu Chen},
  booktitle = {Proc. IEEE/RSJ Int. Conf. Intell. Robots Syst. (IROS)},
  pages     = {12124--12131},
  year      = {2024},
  doi       = {10.1109/IROS58592.2024.10802284}
}

@inproceedings{kwok2025robomonkey,
  title     = {{RoboMonkey}: Scaling Test-Time Sampling and Verification for Vision-Language-Action Models},
  author    = {Jacky Kwok and Christopher Agia and Rohan Sinha and Matt Foutter and Shulu Li and Ion Stoica and Azalia Mirhoseini and Marco Pavone},
  booktitle = {Proc. Conf. Robot Learn. (CoRL)},
  pages     = {3200--3217},
  year      = {2025}
}

@incollection{gat1998three,
  title     = {On Three-Layer Architectures},
  author    = {Erann Gat},
  booktitle = {Artificial Intelligence and Mobile Robots},
  editor    = {David Kortenkamp and R. Peter Bonasso and Robin Murphy},
  publisher = {AAAI Press/MIT Press},
  pages     = {195--210},
  year      = {1998}
}

@article{labbe2019rtabmap,
  title   = {{RTAB-Map} as an Open-Source Lidar and Visual Simultaneous Localization and Mapping Library for Large-Scale and Long-Term Online Operation},
  author  = {Mathieu Labb{\'e} and Fran{\c{c}}ois Michaud},
  journal = {J. Field Robot.},
  volume  = {36},
  number  = {2},
  pages   = {416--446},
  year    = {2019},
  doi     = {10.1002/rob.21831}
}

@inproceedings{macenski2020marathon,
  title     = {The {Marathon} 2: A Navigation System},
  author    = {Steve Macenski and Francisco Mart{\'i}n and Ruffin White and Jonatan {Gin{\'e}s Clavero}},
  booktitle = {Proc. IEEE/RSJ Int. Conf. Intell. Robots Syst. (IROS)},
  pages     = {2718--2725},
  year      = {2020},
  doi       = {10.1109/IROS45743.2020.9341207}
}

@article{clark2026molmopoint,
  title   = {{MolmoPoint}: Better Pointing for {VLMs} with Grounding Tokens},
  author  = {Christopher Clark and Yue Yang and Jae Sung Park and Zixian Ma and Jieyu Zhang and Rohun Tripathi and others},
  journal = {arXiv preprint arXiv:2603.28069},
  year    = {2026}
}

@misc{qwenteam2026qwen38,
  title        = {{Qwen3.8-27B}},
  author       = {{Qwen Team}},
  year         = {2026},
  month        = aug,
  howpublished = {Hugging Face model card},
  url          = {https://huggingface.co/Qwen/Qwen3.8-27B},
  note         = {Accessed: Nov. 16, 2026}
}

@article{gemmateam2026gemma4,
  title   = {Gemma 4 Technical Report},
  author  = {{Gemma Team}},
  journal = {arXiv preprint arXiv:2607.02770},
  year    = {2026}
}

@article{li2024behavior1k,
  title   = {{BEHAVIOR-1K}: A Human-Centered, Embodied {AI} Benchmark with 1,000 Everyday Activities and Realistic Simulation},
  author  = {Chengshu Li and Ruohan Zhang and Josiah Wong and Cem Gokmen and Sanjana Srivastava and Roberto Mart{\'i}n-Mart{\'i}n and others},
  journal = {arXiv preprint arXiv:2403.09227},
  year    = {2024}
}

@article{larchenko2025rlc,
  title   = {Task Adaptation of Vision-Language-Action Model: 1st Place Solution for the 2025 {BEHAVIOR} Challenge},
  author  = {Ilia Larchenko and Gleb Zarin and Akash Karnatak},
  journal = {arXiv preprint arXiv:2512.06951},
  year    = {2025}
}

@inproceedings{sundaralingam2023curobo,
  title     = {{cuRobo}: Parallelized Collision-Free Robot Motion Generation},
  author    = {Balakumar Sundaralingam and Siva Kumar Sastry Hari and Adam Fishman and Caelan Garrett and Karl Van Wyk and Valts Blukis and Alexander Millane and Helen Oleynikova and Ankur Handa and Fabio Ramos and Nathan Ratliff and Dieter Fox},
  booktitle = {Proc. IEEE Int. Conf. Robot. Autom. (ICRA)},
  pages     = {8112--8119},
  year      = {2023}
}

@article{bi2026vlatouch,
   author  = {Bi, Jianxin and Ma, Kevin Yuchen and Hao, Ce and Shou, Mike Zheng and Soh, Harold},
   title   = {{VLA-Touch}: Enhancing Vision-Language-Action Models With Dual-Level Tactile Feedback},
   journal = {IEEE Robot. Autom. Lett.},
   volume  = {11},
   number  = {7},
   pages   = {8487--8494},
   month   = jul,
   year    = {2026},
   doi     = {10.1109/LRA.2026.3692345}
 }

@article{glossop2026cast,
   author  = {Glossop, Catherine and Chen, William and Bhorkar, Arjun and Shah, Dhruv and Levine, Sergey},
   title   = {{CAST}: Counterfactual Labels Improve Instruction Following in Vision-Language-Action Models},
   journal = {IEEE Robot. Autom. Lett.},
   volume  = {11},
   number  = {10},
   pages   = {11785--11792},
   month   = oct,
   year    = {2026}
 }

@article{korekata2025affordancerag,
   author  = {Korekata, Ryosuke and Xie, Quanting and Bisk, Yonatan and Sugiura, Komei},
   title   = {Affordance {RAG}: Hierarchical Multimodal Retrieval With Affordance-Aware Embodied Memory for Mobile Manipulation},
   journal = {IEEE Robot. Autom. Lett.},
   volume  = {10},
   year    = {2025}
 }

@article{song2025vlmsocialnav,
   author  = {Song, Daeun and Liang, Jing and Payandeh, Amirreza and Raj, Amir Hossain and Xiao, Xuesu and Manocha, Dinesh},
   title   = {{VLM-Social-Nav}: Socially Aware Robot Navigation Through Scoring Using Vision-Language Models},
   journal = {IEEE Robot. Autom. Lett.},
   volume  = {10},
   number  = {1},
   pages   = {508--515},
   month   = jan,
   year    = {2025}
 }

\end{document}